\documentclass{article}
\usepackage{iclr2025_conference,times}
\usepackage[protrusion=false,expansion=false]{microtype}
\usepackage{graphicx}
\usepackage{booktabs}
\usepackage{hyperref}
\usepackage[T1]{fontenc}
\usepackage[utf8]{inputenc}
\usepackage{enumitem}
\usepackage{array}
\usepackage{url}
\usepackage{amsmath}
\usepackage{amssymb}
\usepackage{mathtools}
\usepackage{amsthm}
\usepackage{mathrsfs}
\usepackage{algorithm}
\usepackage{algorithmic}
\hypersetup{pdftitle={Generalized Residual Closure: A Unified Theory of Continual Learning and Recursive Self-Improvement},pdfauthor={DongXu Li},pdfsubject={Continual learning and recursive self-improvement},pdfkeywords={continual learning, recursive self-improvement, generalized residual closure, causal learning}}

\theoremstyle{plain}
\newtheorem{theorem}{Theorem}[section]

\newtheorem{corollary}[theorem]{Corollary}
\theoremstyle{definition}
\newtheorem{definition}[theorem]{Definition}
\newtheorem{axiom}[theorem]{Axiom}
\theoremstyle{remark}

\newcommand{\argmin}{\mathop{\mathrm{arg\,min}}}

\newenvironment{algorithmbox}{\begin{center}\begin{minipage}{0.97\columnwidth}\small\hrule\vspace{3pt}}{\vspace{3pt}\hrule\end{minipage}\end{center}}
\newcommand{\algline}[1]{\texttt{#1}\\[-1pt]}

\newcommand{\E}{\mathcal E}

\newcommand{\Rres}{\mathfrak R}
\newcommand{\Mmach}{\mathsf M}
\newcommand{\Cmap}{\mathsf C}
\newcommand{\Umap}{\mathsf U}
\newcommand{\Vpot}{\mathcal V}

\newcommand{\Eexp}{\mathbb E}

\newcommand{\KL}{D_{\mathrm{KL}}}

\newcommand{\Close}{\operatorname{Close}}
\newcommand{\Def}{\operatorname{Def}}

\newcommand{\Profile}{\operatorname{Profile}}
\newcommand{\CPre}{\operatorname{CPre}}
\newcommand{\Attr}{\operatorname{Attr}}
\newcommand{\LeastLawfulClose}{\operatorname{LeastLawfulClose}}

\title{Generalized Residual Closure: A Unified Theory of Continual Learning and Recursive Self-Improvement}
\author{DongXu Li \\
Xi'an Jiaotong University \\
Plokerm AI Lab \\
\texttt{skey@stu.xjtu.edu.cn}}
\iclrfinalcopy
\begin{document}
\maketitle
\begin{abstract}
Continual learning becomes a single mathematical problem when a learning system is treated as a causal process that must keep its future-relevant relations usable while incorporating new interaction. We introduce \emph{Generalized Residual Closure} (GRC), whose primitive is a contract-relative residual between a predicted joint continuation and the continuation returned by the world. A recursive semi-closed system maintains a callable relation kernel, an active expansion ring, a compressed closure memory, a recurrent state, and a representation language. Its memory stores closure-continuation kernels that preserve outputs, effects, successors, feedback, and the next update. The update is one minimal lawful closure operation. It transforms an existing relation, carries the system to a finer representation, or performs both. Task boundaries are optional metadata, and training, inference, memory, control, and architecture change are instances of one process.

We formalize three axioms: universe and return closure, causal inertia, and local-priority entropy maximization. Under a registered continuation contract, they induce a smallest joint-continuation quotient, an exact relation--representation residual decomposition, and a stable--plastic update geometry. We prove that the protected feasible update is a Schur-complement plasticity kernel, that every finite causal transport of closed relations yields compositional transfer, and that recursively compiling successful closures produces a monotone capability-growth chain whenever each compiled state returns to a maximal regenerable learning core. We give GRC-Continual, an implementation that wraps gradient, replay, retrieval, Bayesian, energy, diffusion, reinforcement-learning, and control solvers inside the same residual-routing and authorization loop. Existing methods arise as restricted coordinate, scale, or memory sectors of this kernel. The resulting theory supplies a direct contract-relative foundation for persistent learning, certified causal transport, and recursive self-improvement across model classes and system scales.
\end{abstract}

\section{Introduction}

Continual learning is the causal continuation of future-effective relations. A learning system operates on an interaction stream whose observations, actions, feedback, successors, and update responsibilities form one joint process. Continual-learning research supplies replay, regularization, isolation, expansion, and fast adaptation mechanisms \citep{mccloskey1989catastrophic,kirkpatrick2017overcoming,lopezpaz2017gradient,rolnick2019experience,dohare2024loss}. GRC makes the primitive decision explicit: each new interaction selects the smallest lawful object to transform, carry, or jointly extend. Task boundaries become optional metadata, while relation ownership and closure gain determine the update.

GRC makes that decision part of the mathematics. A deployed machine is a \emph{recursive semi-closed system}: its persistent state contains a callable relation kernel and its active ring opens, tests, revises, and recompiles that kernel. The system predicts a joint future consisting of output, action effect, state successor, evidence, resource use, and update continuation. The realized joint future produces a typed residual. A GRC step closes this residual by the least change that satisfies the registered contract. The contract records the ordinary interface, protected capabilities, allowed interventions, future queries, resource budget, and admissible risk vector.

The central identity is
\begin{equation}
 \Mmach_{t+1}=\LeastLawfulClose_{\Xi_t}(\Mmach_t,\Rres_t^{\Xi_t}).
 \label{eq:mother}
\end{equation}
\begin{equation}
 \Rres_t^{\Xi_t}=\Def_{\Xi_t}(\Cmap_{t+1}\Umap_t,\bar{\Umap}_t\Cmap_t).
 \label{eq:motherres}
\end{equation}
Here $\Cmap_t$ is the current compression into a callable kernel, $\Umap_t$ is the detailed interaction, and $\bar{\Umap}_t$ is the compressed continuation induced by the candidate. Equation~\eqref{eq:mother} is the minimal kernel. Gradient descent, backpropagation, predictive coding, free-energy minimization, Bellman updates, diffusion denoising, replay, model editing, architectural expansion, and meta-learning are coordinate realizations of its residual and closure maps.

The paper makes five contributions.
\begin{enumerate}[leftmargin=*,itemsep=1pt,topsep=2pt]
\item We define recursive semi-closed systems, future-operational identity, and closure memory, then state three operational axioms that generate one causal learning dynamics.
\item We prove a minimal joint-continuation closure theorem and an exact decomposition of residual information into a relation component and a representation component. The two components yield a gated relation--representation normal form, with alternation under the stated persistence, separation, and solver-completeness conditions.
\item We derive the protected stable--plastic update in closed form. The Schur-complement kernel gives every legal new direction after old relations are held fixed and provides an exact trigger for representation generation.
\item We prove a causal-transport theorem for transfer and compositional generalization, and a recursive growth theorem for self-improvement of both the learned capability and the closure operator.
\item We specify GRC-Continual as an auditable algorithm with explicit residual typing, routing, structural carry, memory compression, replay regeneration, multi-scale scheduling, and commit tests. The same interface applies to supervised, self-supervised, generative, energy, reinforcement, control, and agentic systems.
\end{enumerate}

This is a theory paper. Its results are stated as theorems and exact reductions, with an executable algorithmic realization. Backend instantiations are determined by the registered continuation contract.

\section{Contract and Recursive Semi-Closed Systems}

\subsection{The registered continuation contract}

Continual learning has a well-defined meaning only relative to the future interactions that a system is required to support. We seal this information in
\begin{equation}
 \Xi=(\partial,\Pi,\mathcal Q,H,\ell,\mathcal D,\mathcal C_{\rm old},B,\varepsilon).
 \label{eq:contract}
\end{equation}
The boundary $\partial$ specifies observations and actions. $\Pi$ is the registered policy and intervention family. $\mathcal Q$ is the future-query family over horizon $H$. The loss $\ell$ and discrepancy $\mathcal D$ specify prediction, control, energy, or resource criteria. $\mathcal C_{\rm old}$ is the old-capability envelope. $B$ is the sample, compute, latency, storage, and interface budget. $\varepsilon$ is the allowed vector of old-risk and continuation errors.

\begin{definition}[Recursive semi-closed system]
A recursive semi-closed system is
\begin{equation}
 \E_t=\left[E_t\triangleright(K_t\rightleftarrows R_t)\right]_{B_t,\partial_t,\Xi_t}
 = (K_t,R_t,B_t,L_t,\Lambda_t,\partial_t,\Xi_t).
 \label{eq:rsystem}
\end{equation}
The persistent kernel $K_t$ is a callable compression of relations. The active ring $R_t$ is a temporary expansion used for search, evidence, and revision. $B_t$ is closure memory, $L_t$ is recurrent state, $\Lambda_t$ is the representation or program language, and $\partial_t$ is the current information boundary. $E_t$ owns calls, effects, feedback, resources, evidence, and unfinished responsibilities.
\end{definition}

The term semi-closed specifies a precise operating regime. Internal state returns to an ordinary interface and remains updateable, while the information boundary opens whenever a future-relevant residual requires a new distinction. The system is a continually reopenable relation.

\subsection{Three axioms}

\begin{axiom}[Universe and return closure $U$]
Every committed internal construction has a lawful return map to the registered interface. For a representation $\pi$, there exists a decoder or action map $g$ such that $f(x)\simeq_{\Xi}g(\pi(x))$ for every registered query and intervention. A latent state enters the evidence ledger until its deployable return is compiled and certified.
\end{axiom}

\begin{axiom}[Causal inertia $I$]
An update preserves the future-operational identity of every relation that remains valid. If $C_t$ and $C_{t+1}$ are parent and child encoders and $U_e$ is a detailed event transition, there exists a compressed transition $\bar U_e$ with
\begin{equation}
 C_{t+1}U_e\simeq_{\Xi}\bar U_e C_t.
 \label{eq:commute}
\end{equation}
The identity includes the relation, its applicability conditions, evidence, optimizer state, normalization, random state, and update responsibility required by future calls.
\end{axiom}

\begin{axiom}[Local-priority entropy maximization $L$]
The system creates or retains a distinction when a registered future query, intervention, or update can use it. Among all legal states that satisfy $U$ and $I$, the system chooses the coarsest state that closes the active residual while maximizing the retained conditional information about registered future responses and updates.
\end{axiom}

The axioms form the causal chain
\begin{equation}
 \text{distinction}\;\to\;\text{relation}\;\to\;\text{feedback}\;\to\;\text{stable closure}\;\to\;\text{decoupling}\;\to\;\text{larger closure}.
 \label{eq:chain}
\end{equation}
The same chain appears as a synaptic update, a memory write, a new feature, a policy improvement, a tool call, or a self-modification of the learning rule.

\subsection{Future-operational identity and memory}

For a history $h$, define its registered future profile by
\begin{equation}
 \Profile_{\Xi}(h)=\left\{\mathcal L(\operatorname{Resp}^{+}(h,c)):
 c\in\mathcal Q\times\Pi,\ 0\leq\tau\leq H\right\},
 \label{eq:profile}
\end{equation}
where $\operatorname{Resp}^{+}$ contains future output, action effect, state successor, feedback, resource use, and the next legal update. Two histories are equivalent when their profiles agree. The quotient is
\begin{equation}
 h\sim_{\Xi}h'\quad\Longleftrightarrow\quad
 \Profile_{\Xi}(h)=\Profile_{\Xi}(h'),
 \qquad K_{\Xi}^{\star}=\mathcal H/\!\sim_{\Xi}.
 \label{eq:quotient}
\end{equation}

This gives the precise meaning of ``memory is communication closure.'' A memory item is a reusable relation together with its applicability background, evidence, update rule, uncertainty, causal parents, and change detector. It stores the closure-continuation kernel that preserves outputs, effects, successors, feedback, and the next update. We use the tuple
\begin{equation}
 m=(k,\rho,z,a,o,u,pa,\tau,\chi,\Gamma),
 \label{eq:memory}
\end{equation}
where $k$ is a context key, $\rho$ a relation, $z$ a representation, $a$ an action or query, $o$ an outcome, $u$ uncertainty, $pa$ causal parents, and $\tau$ a time scale. The predicate $\chi$ reactivates the item when its registered continuation changes, and $\Gamma$ is the compressed updater that satisfies the update-commutation condition. Raw history may be discarded exactly when it is conditionally irrelevant to every registered future response and update.

\section{The Generalized Residual Closure Kernel}

\subsection{Joint continuation and typed residuals}

Let an event $e$ contain an observation, action, or intervention and let $W_e(dy,ds',de'\mid s)$ be the joint feedback--successor kernel. The parent predicts $\widehat W_e$ and the environment returns $W_e$. The generalized residual is the contract-relative defect
\begin{equation}
 \Rres_e^{\Xi}=\Def_{\Xi}(W_e,\widehat W_e).
 \label{eq:residual}
\end{equation}
Its projections include prediction error, score or likelihood error, temporal-difference error, Bellman residual, diffusion denoising error, energy phase error, control transition error, intervention-mechanism error, state aliasing, missing memory, distribution shift, update insufficiency, and resource excess. All are differences between a predicted and a realized continuation.

For a differentiable backend with output $F_z(x)$ and state $z=(\theta,m,q)$, a useful local form is
\begin{equation}
 r_t=\mathcal D(y_t,F_{z_t}(x_t);q_t),\qquad
 J_t=\frac{\partial F_z(x_t)}{\partial z}\bigg|_{z=z_t}.
 \label{eq:localres}
\end{equation}
The update has the unified form
\begin{equation}
 z_{t+1}=z_t+\eta_tP_tJ_t^{\top}W_tr_t+B_tr_t,
 \label{eq:unifiedupdate}
\end{equation}
where $P_t$ is the protected feasible metric, $W_t\succeq0$ weights residual coordinates, and $B_t$ routes fast state, memory, retrieval, or structural carry. Equation~\eqref{eq:unifiedupdate} contains ordinary backpropagation when $P_t=I$ and $B_t=0$.

\subsection{Least lawful closure}

Let $\mathcal C_{\Xi}(\E,r)$ be the set of candidate children that compile to the ordinary interface, satisfy old-capability and resource contracts, retain update sufficiency, and reduce the residual within $\varepsilon$. Let the lexicographic cost be
\begin{equation}
 \omega(\E',\E)=\bigl(\text{mode},\text{new state},\text{bytes},\text{FLOPs},
 \text{latency},\|\Delta\|_{H}\bigr),
 \label{eq:cost}
\end{equation}
with mode order ${\rm NoOp}\prec{\rm Transform}\prec{\rm Carry}\prec{\rm Joint}$. Then
\begin{equation}
 \LeastLawfulClose_{\Xi}(\E,r)=
 \argmin_{\E'\in\mathcal C_{\Xi}(\E,r)}\omega(\E',\E).
 \label{eq:leastlawful}
\end{equation}
If the lawful set is empty, the system returns a typed request for evidence, a boundary expansion, or a buffered unresolved residual. Therefore every committed update has an owner, write scope, old-capability certificate, update certificate, and resource ledger.

For a kernel $K$ let $\mathcal R_{\Xi,K}(\lambda)$ be the residuals closable by a lawful ring with normalized resource level at most $\lambda$. The closure load is the Minkowski gauge
\begin{equation}
 q_{\Xi,K}(r)=\inf\{\lambda>0:r\in\mathcal R_{\Xi,K}(\lambda)\}.
 \label{eq:closureload}
\end{equation}
The cases $q_{\Xi,K}(r)\leq1$ and $q_{\Xi,K}(r)>1$ define same-grade transformation and representation carry. A persistent residual beyond the current closure load enlarges the quotient, memory support, or representation language.

\subsection{The two phases of closure}

GRC has two complementary modes.
\begin{description}[leftmargin=*,style=nextline,itemsep=2pt]
\item[Kernel-to-ring (relation closure).] A stable parent kernel exists. The residual is routed to its causal neighborhood, and an existing relation is transformed under protected constraints. The relation becomes a reusable edge in the closure graph.
\item[Ring-to-kernel (representation closure).] When the current parent has exhausted its lawful closure load, the active ring expands into a new feature, expert, memory cell, rank direction, program primitive, or observation boundary. The candidate starts as an unresolved representation and becomes a kernel after future and update sufficiency are verified.
\end{description}

The gate is a closure gain. For local potential $\Vpot_i$, candidate change $\Delta V_i=V_i^{\rm old}-V_i^{\rm cand}$, and temperature $\tau_i$, define
\begin{equation}
 \alpha_i=\sigma\!\left(\frac{\Delta V_i}{\tau_i}\right),
 \qquad
 \mu_i^+=\Pi_{[0,M_i]}\bigl[\mu_i+I_i^{\rm close}+I_i^{\rm reuse}+I_i^{\rm evidence}
 -C_i^{\rm conflict}-C_i^{\rm leak}\bigr].
 \label{eq:gate}
\end{equation}
The variable $\mu_i$ is a persistent attention and relation-credit account. Reading consults credit, updating consults the residual gap, and dispersion removes redundant or conflicting closures. A residual with positive lawful gain is committed. A residual with zero gain remains in the unresolved ledger and triggers search or evidence acquisition.

\subsection{Multi-scale recursion}

Let $z^{(k)}$ denote the state at scale $k$, from fast activations to slow relations, policies, programs, and meta-learners. The recursive semi-closed update is
\begin{equation}
 z_{t+1}^{(k)}=z_t^{(k)}+\eta_k\alpha_t^{(k)}
 \mathcal R_k\bigl(r_t,z_t^{(k)}\bigr),
 \qquad \eta_{k+1}\leq\eta_k.
 \label{eq:multiscale}
\end{equation}
Fast scales absorb local residuals, intermediate scales compile relations, and slow scales alter the representation language or the closure operator. Replay regeneration opens a compressed kernel and recomputes its future response. Replay is therefore a closure operation inside the same continual process.

\section{Main Theoretical Results}

We state results relative to a registered continuation contract. Throughout the theorem section, state, feedback, action, and history spaces are standard Borel, the registered query and intervention families are finite or countably generated, and all continuation and update kernels are measurable. The induced future-operational equivalence is assumed smooth, so its quotient is standard Borel. The candidate grammar and compiler are frozen during one commit, the residual is measurable, and exact shadow evaluation is available before an atomic commit. The finite-state versions are exact finite algorithms. Approximate versions replace equality by the contract discrepancy $d_{\Xi}$.

\subsection{Minimal joint-continuation closure}

\begin{theorem}[Minimal joint-continuation quotient]
Let $W_a$ be the joint feedback--successor kernel for a finite or standard Borel state space and a registered action family $\mathcal A$. Starting from the sigma-algebra $\mathcal F_0$ of protected interface facts, recursively define
\begin{equation}
 \mathcal F_{n+1}=\sigma\!\left(\mathcal F_n,\{x\mapsto W_a(A\times D\mid x):a\in\mathcal A,\ A\in\mathcal Y,\ D\in\mathcal F_n\}\right),
 \qquad \mathcal F_{\star}=\sigma\!\left(\bigcup_n\mathcal F_n\right).
 \label{eq:sigclosure}
\end{equation}
Then $\mathcal F_{\star}$ is the smallest sigma-algebra containing the protected facts and closed under every registered joint continuation. There exists a measurable quotient $C_{\star}:X\to K_{\star}$ and kernels $\bar W_a$ such that
\begin{equation}
 (\operatorname{id}\times C_{\star})_{\#}W_a=\bar W_aC_{\star},
 \label{eq:kernelfactor}
\end{equation}
and every joint-continuation sufficient representation refines the quotient $C_{\star}$, equivalently the minimal quotient is a measurable function of any such representation.
\end{theorem}
\begin{proof}
Monotonicity of the sigma-algebra construction gives $\mathcal F_n\subseteq\mathcal F_{n+1}$. The union sigma-algebra is therefore closed under all measurable continuation probabilities. The induced equivalence relation identifies states agreeing on all sets in $\mathcal F_{\star}$. The standard Borel factorization theorem produces the quotient map and the induced kernels. Minimality follows by induction: every closed sigma-algebra containing $\mathcal F_0$ contains every $\mathcal F_n$, hence contains $\mathcal F_{\star}$.
\end{proof}

\begin{corollary}[What a memory item must preserve]
A compressed memory is valid for the registered contract exactly when it preserves the quotient's future output, effect, successor, feedback, and update kernels. This is the update-sufficient closure-continuation memory used by GRC.
\end{corollary}

\subsection{Relation--representation residual decomposition}

Let $H$ be history, $K=C(H)$ the current representation, $B$ the background, and $Y^+$ the future joint response. With log loss and current model $q(Y^+\mid K,B)$,
\begin{equation}
\begin{split}
 \Eexp\log\frac{p(Y^+\mid H,B)}{q(Y^+\mid K,B)}
 &=\underbrace{I(Y^+;H\mid K,B)}_{\mathcal R_{\rm repr}}\\[-1mm]
 &\quad+\underbrace{\Eexp\KL\!\left(p(Y^+\mid K,B)\,\Vert\,q(Y^+\mid K,B)\right)}_{\mathcal R_{\rm rel}}.
\end{split}
 \label{eq:decomp}
\end{equation}

\begin{theorem}[Exact two-mode residual decomposition]
The decomposition in~\eqref{eq:decomp} is exact. $\mathcal R_{\rm rel}$ is the defect that can be closed inside the current representation, while $\mathcal R_{\rm repr}$ is the future-relevant distinction omitted by that representation. Adding a variable $Z$ that is a measurable function of $H$ reduces the representation residual by
\begin{equation}
 \mathcal R_{\rm repr}(K)-\mathcal R_{\rm repr}(K,Z)=I(Y^+;Z\mid K,B)\geq0.
 \label{eq:reprgain}
\end{equation}
In a Hilbert response space, $g-\widehat g=(P_{\mathcal V}g-\widehat g)+(I-P_{\mathcal V})g=:r_T+r_R$ with orthogonal squared norms. $r_T$ drives relation transformation and $r_R$ generates a new representation direction.
\end{theorem}
\begin{proof}
Add and subtract $\log p(Y^+\mid K,B)$ inside the expected log ratio, then apply the chain rule for conditional mutual information. The second identity is the chain rule $I(Y^+;H\mid K,B)-I(Y^+;H\mid K,Z,B)=I(Y^+;Z\mid K,B)$. The Hilbert statement is the orthogonal projection theorem.
\end{proof}

This theorem gives the mathematical form of the relation-learning and representation-learning alternation. A residual first tests the current causal neighborhood. When the neighborhood can reduce $\mathcal R_{\rm rel}$, the system performs a relation update. When the residual lies outside the current response subspace, it creates a representation and returns to relation closure in the enlarged space.

\subsection{Fixed-quotient obstruction and two-mode normal form}

Let an incumbent state $z$ alias future branches $b$ with probabilities $\pi_b$, and let $r_b(a)$ be the continuation risk of a same-identity action $a$. Define the aliasing gap
\begin{equation}
 \delta_{\Xi}(z)=\inf_a\sum_b\pi_b r_b(a)-\sum_b\pi_b\inf_a r_b(a)\geq0.
 \label{eq:aliasgap}
\end{equation}
\begin{theorem}[Fixed-quotient obstruction]
Assume a common convex action space and branchwise continuation risks $r_b$ that are $\mu$-strongly convex, with minimizers $a_b^\star$. Let $a^\dagger\in\argmin_a\sum_b\pi_b r_b(a)$. Then
\begin{equation}
 \delta_{\Xi}(z)\geq\frac{\mu}{2}\sum_b\pi_b\|a^\dagger-a_b^\star\|^2.
\label{eq:aliasbound}
\end{equation}
The gap vanishes exactly when the branchwise minimizers share a common action. If the risks have a common Hessian, $a^\dagger=\sum_b\pi_ba_b^\star$ and the bound takes the barycentric form.
\end{theorem}
\begin{proof}
Strong convexity gives $r_b(a^\dagger)-r_b(a_b^\star)\geq(\mu/2)\|a^\dagger-a_b^\star\|^2$ for each branch. Multiply by $\pi_b$ and sum. Equality in the nonnegative gap requires a common minimizer, and a common minimizer makes the gap zero.
\end{proof}

Within a regular future-identity stratum, every persistent update decomposes into a vertical Transform component tangent to the current quotient fibre and a horizontal Carry component that refines the quotient. In the linear sector, let $K_{\rm plast}=BP_HB^\top$, $\Pi_T=K_{\rm plast}K_{\rm plast}^{\dagger}$, and
\begin{equation}
 r_T=\Pi_T r,\qquad r_R=(I-\Pi_T)r.
 \label{eq:residualsplit}
\end{equation}
The gate selects Transform when $\|r_R\|\leq\eta_R$ and $\|r_T\|>\eta_T$, Carry when $\|r_R\|>\eta_R$ passes persistence and future-separation tests, and Joint when both components are active. This is a gated normal form. Under a finite candidate grammar, complete same-grade and structural solvers, and the stated persistence and separation tests, every accepted update sequence is a sequence of protected relation closures interleaved with representation carries.

\subsection{Finite Hankel--Schur representation closure}
Let $P$ be a finite set of past histories and $S$ a finite set of registered future tests. For a scalar continuation functional $F$, define the finite relation matrix $H=\mathsf H[P,S]$ by $H_{p,s}=F(p,s)$. Assume $H$ is invertible. For a new past $h$ and future test $w$, the current relation kernel predicts
\begin{equation}
 \widehat F(h,w)=\mathsf H[h,S]H^{-1}\mathsf H[P,w],
 \qquad
 r(h,w)=F(h,w)-\widehat F(h,w).
 \label{eq:hankelresidual}
\end{equation}
\begin{theorem}[Necessary representation generation]
If the augmented matrix is
\begin{equation}
 H^+=\begin{pmatrix}H&b\\c^\top&d\end{pmatrix},\qquad
 b=\mathsf H[P,w],\quad c=\mathsf H[h,S],\quad d=F(h,w),
\end{equation}
then
\begin{equation}
 \operatorname{rank}(H^+)=\operatorname{rank}(H)+\mathbf 1_{\{r(h,w)\neq0\}}.
 \label{eq:hankelrank}
\end{equation}
Thus a nonzero Schur residual is an exact certificate that the registered relation basis cannot represent the new past--future distinction. A zero residual certifies closure only relative to the registered probe family. A carry is required whenever the contract protects the existing basis and the candidate grammar contains no lawful same-grade closure.
\end{theorem}
\begin{proof}
Multiplying $H^+$ on the left and right by the invertible block elimination matrices that clear $b$ and $c^\top$ gives $\operatorname{diag}(H,d-c^\top H^{-1}b)$. The rank identity follows immediately.
\end{proof}
This finite normal form is the algebraic bridge to predictive-state representations, spectral system identification, and weighted automata \citep{littman2001predictive,boots2011predictive,balle2014spectral}. It identifies representation growth by an independently testable future relation, rather than by parameter count.

\subsection{Stable--plastic closure geometry}

Let $Ad=0$ encode protected old responsibilities, $Bd$ be the new response, $H\succ0$ a learning metric, and $r$ a new residual. Any auxiliary carry term is required to have range in $\ker A$ or to pass through the same constrained solver. Consider
\begin{equation}
 \min_{Ad=0}\frac12\|r-Bd\|_2^2+\frac{1}{2\eta}d^{\top}Hd.
 \label{eq:qp}
\end{equation}
Define
\begin{equation}
 P_H=H^{-1}-H^{-1}A^{\top}(AH^{-1}A^{\top})^{\dagger}AH^{-1},
 \qquad K_{\rm plast}=BP_HB^{\top}.
 \label{eq:ph}
\end{equation}

\begin{theorem}[Stable--plastic compatibility]
The unique minimizer of~\eqref{eq:qp} is
\begin{equation}
 d^{\star}=\eta P_HB^{\top}(I+\eta K_{\rm plast})^{-1}r,
 \qquad
 r^{+}=(I+\eta K_{\rm plast})^{-1}r.
 \label{eq:closedform}
\end{equation}
It satisfies $Ad^{\star}=0$, $K_{\rm plast}\succeq0$, and $\|r^{+}\|_{W}\leq\|r\|_{W}$ for every $W\succeq0$ commuting with $K_{\rm plast}$. If $r\in\ker K_{\rm plast}$, no feasible same-identity edit can reduce the residual to first order. GRC routes the residual to search, evidence acquisition, or representation generation. When $A=0$, $H=I$, and $B=J_\theta f$, $K_{\rm plast}=JJ^{\top}$ is the neural tangent kernel.
\end{theorem}
\begin{proof}
The KKT conditions for~\eqref{eq:qp} give $Hd/\eta-B^{\top}(r-Bd)+A^{\top}\lambda=0$ and $Ad=0$. Eliminating $\lambda$ yields the $H$-orthogonal projector $P_H$. Substitution gives~\eqref{eq:closedform}. Positive semidefiniteness follows from $K_{\rm plast}=BP_HB^{\top}$. The residual relation is a resolvent of a positive semidefinite operator, hence is nonexpansive in every commuting weighted norm. A residual in the null space has zero response under every feasible direction, proving the carry trigger.
\end{proof}

The kernel is a Schur complement of the full response Gram matrix. It is the exact amount of new plasticity left after the old relation has been protected. EWC, SI, MAS, GEM, A-GEM, OGD, and orthogonal weight modification select approximations to $A$ and $H$ or approximations to the projection $P_H$ \citep{kirkpatrick2017overcoming,zenke2017continual,lopezpaz2017gradient,chaudhry2019agem,farajtabar2020ogd}.

\subsection{Causal transport and compositional generalization}

Let $F_i^S$ be source relations and $F_i^T$ target relations. A causal transport $T$ is a measurable map satisfying
\begin{equation}
 TF_i^S=F_i^TT,\qquad T^+U_e^S=U_{\Lambda(e)}^TT.
 \label{eq:transport}
\end{equation}

\begin{theorem}[Causal transport closure]
If~\eqref{eq:transport} holds, then for every finite legal composition $F_{i_n}^S\circ\cdots\circ F_{i_1}^S$,
\begin{equation}
 T(F_{i_n}^S\circ\cdots\circ F_{i_1}^S)=
 (F_{i_n}^T\circ\cdots\circ F_{i_1}^T)T.
 \label{eq:comptransport}
\end{equation}
If relation $i$ has transport defect at most $\delta_i$ and target Lipschitz factor $L_i$, the composed defect satisfies
\begin{equation}
 e_n\leq e_0\prod_{j=1}^{n}L_j+
 \sum_{i=1}^{n}\delta_i\prod_{j=i+1}^{n}L_j.
 \label{eq:comperror}
\end{equation}
Thus transfer, causal generalization, and compositional generalization share one criterion: the transported relation must remain callable and updateable in the target background.
\end{theorem}
\begin{proof}
Equation~\eqref{eq:comptransport} follows by induction on $n$ using the first equality in~\eqref{eq:transport}. For approximate transport, insert and subtract the exact transported relation at each composition and apply the Lipschitz inequality. The resulting telescoping sum is~\eqref{eq:comperror}.
\end{proof}

\subsection{Recursive self-improvement and growth}

Write the complete system as $M_t=(K_t,G_t)$, where $K_t$ is the capability closure and $G_t$ is the generator that searches, routes, compresses, and authorizes closures. Object-level learning is
\begin{equation}
 K_{t+1}=\Close(K_t,r_t;G_t),
 \label{eq:objectlevel}
\end{equation}
and the generator itself receives a residual
\begin{equation}
 r_t^G=\Def_{\Xi_t}(F_t^{\rm learn},\widehat F_t^{\rm learn}),\qquad
 G_{t+1}=\Close(G_t,r_t^G).
 \label{eq:metalvl}
\end{equation}
This is the exact definition of recursive self-improvement: GRC acts on the operator that produces GRC updates. The recursive grade state is $S_t=(L_t,\Theta_t,G_t)$, where $L_t$ is the relation language, $\Theta_t$ is the representation and architecture, and $G_t$ is the closure generator. A successful grade-$s$ ring is compiled as
\begin{equation}
 K_s=\operatorname{Compile}_s(R_s)\in\mathcal R_{s+1}=\operatorname{Open}_{s+1}(K_s),
 \label{eq:gradeclosure}
\end{equation}
so every learned relation becomes a generator condition for the next grade.

Define the resource-indexed future capability domain
\begin{equation}
 \mathscr C_{\Xi}(M)=\{(\tau,b,\epsilon,\delta):\text{protocol }\tau\text{ is executable with cost }\leq b,\
 \text{error }\leq\epsilon,\text{ risk }\leq\delta,\text{ and completion returns to a learning-ready state}\}.
 \label{eq:capdomain}
\end{equation}
Use a legal semantic transport $T$ to define
\begin{equation}
 M\preceq_GM'\quad\Longleftrightarrow\quad
 T\mathscr C_{\Xi}(M)\subseteq\mathscr C_{\Xi'}(M').
 \label{eq:growthorder}
\end{equation}

\begin{theorem}[Recursive growth chain]
Suppose every certified GRC commit preserves old relation semantics, is executable within its budget, returns to a maximal regenerable learning core, and satisfies
\begin{equation}
 T_n\mathscr C(M_{\tau_n})\subseteq\mathscr C(M_{\tau_{n+1}}).
 \label{eq:inclusion}
\end{equation}
Then $M_{\tau_0}\preceq_GM_{\tau_1}\preceq_GM_{\tau_2}\preceq_G\cdots$. If infinitely many rounds contain a strict capability witness, the chain is strictly increasing infinitely often. If each available witness is found and paid for with conditional probability at least $p>0$ at every round, the waiting time to the next strict increase has tail at most $(1-p)^n$ and expectation at most $1/p$.
\end{theorem}
\begin{proof}
Capability-domain inclusion is transitive, so~\eqref{eq:inclusion} gives the monotone chain. The regenerable core ensures that each child is a valid parent for the next closure and remains a source of future adaptation. The probability statement is the geometric tail bound for independent or conditionally lower-bounded success events.
\end{proof}

\section{GRC-Continual: An Executable Algorithm}

The algorithm below is a transaction around an arbitrary backend. It never requires a task identifier. A task boundary can be supplied as evidence, but the routing decision is always made by residual ownership and future closure gain.

\begin{algorithmbox}
\textbf{Algorithm 1: GRC-Continual}\\
\algline{Input: online events $(o_t,a_t)$, machine $\E_t$, contract $\Xi_t$, memory budget $B$}
\algline{1. Seal: record source, version, clock, owner, budget, and protected old responsibilities.}
\algline{2. Predict: open the relevant kernels and produce joint continuation $\widehat W_t$.}
\algline{3. Interact: execute observation, query, action, control, or structural probe; obtain $W_t$.}
\algline{4. Residualize: compute typed $r_t=\Def_{\Xi_t}(W_t,\widehat W_t)$ and its dependency graph.}
\algline{5. Route: score candidate local kernels by causal path, compatibility, uncertainty, and closure gain.}
\algline{6. Transform: solve the protected update~\eqref{eq:qp} in each admissible parent kernel.}
\algline{7. Carry: if the residual lies in the safe-plastic null space, create a feature, expert, rank direction, memory cell, program primitive, or boundary request.}
\algline{8. Regenerate: reopen compressed closures, replay their joint continuations, and update slow scales.}
\algline{9. Compile: promote repeated successful rings to relation kernels with evidence, applicability, update, and recovery tests.}
\algline{10. Authorize and commit: enforce old-capability, update-sufficiency, resource, and return-closure tests. Otherwise buffer or request evidence.}
\algline{11. Improve: evaluate residuals of routing, compression, search, and authorization; apply~\eqref{eq:metalvl} to the learning operator.}
\algline{Output: response, committed child $\E_{t+1}$, unresolved residual ledger.}
\end{algorithmbox}

The minimal implementation exposes four hooks.
\begin{enumerate}[leftmargin=*,itemsep=1pt,topsep=2pt]
\item \texttt{PredictAndEncode} returns a joint continuation and its background.
\item \texttt{ResidualRouter} returns typed residuals and causal candidate kernels.
\item \texttt{ClosureSolve} calls the backend optimizer, planner, sampler, or controller inside a protected feasible set.
\item \texttt{MemoryWrite} stores the relation, evidence, update kernel, recovery test, and unresolved distinctions.
\end{enumerate}
This separation allows a transformer, state-space model, diffusion network, energy model, controller, policy learner, or symbolic program to use the same continual-learning substrate under its registered continuation contract.

\subsection{Memory lifecycle}

GRC memory follows four states: unresolved residual, tested ring, compiled kernel, and background-silent kernel. A background-silent kernel remains in the quotient but leaves the active attention budget. A change detector reopens it when a future response deviates. Compression is accepted when the compressed item preserves the joint continuation and update kernels in~\eqref{eq:kernelfactor}. A zero output residual can still carry an evidence or uncertainty residual, so evidence updates remain part of residualization. A closure memory therefore stores communication and future responsibility in a bounded sufficient kernel.

\subsection{Fast--slow and frequency scheduling}

For closure $i$ with drift rate $v_i$ and check cost $c_i$, the continuous relaxation of a drift--cost objective yields
\begin{equation}
 f_i^{\star}=\sqrt{\frac{a_iv_i}{2c_i}},
 \label{eq:freq}
\end{equation}
where $a_i$ is the contract weight of missed change. Fast residuals therefore receive high-frequency closure checks, while stable background relations are regenerated sparsely. Nested learning, fast weights, selective state-space updates, and delta networks are direct implementations of this scale recursion \citep{neil2017delta,gu2022s4,gu2023mamba,behrouz2025nested}.

\section{One Kernel, Many AI Methods}

Table~\ref{tab:map} lists the exact GRC coordinate selected by common methods. Every entry is a translation of the same closure kernel into a familiar learning sector.

\begin{table*}[t]
\centering\small
\caption{Established learning mechanisms as restricted GRC closure sectors.}
\label{tab:map}
\begin{tabular}{p{0.20\textwidth}p{0.27\textwidth}p{0.43\textwidth}}
\toprule
Mechanism & GRC object & Closure interpretation\\
\midrule
SGD, Adam, natural gradient & $J^\top Wr$ and metric $H$ & Local same-identity relation closure in a fixed quotient.\\
EWC, SI, MAS & $A,H$ or importance metric & Curvature and sensitivity of protected relation responsibilities.\\
GEM, A-GEM, OGD, OWM & $P_H$ & Projection of a residual onto the safe plasticity kernel.\\
Replay, CLS, iCaRL, DER & reopen/regen $K$ & Regeneration of compressed future relations and update evidence.\\
LwF, distillation & interface contract & Preservation of ordinary-return behavior under new evidence.\\
Adapters, LoRA, MoE, PackNet & Carry subspace & Creation of a new closure component when the old kernel is saturated.\\
Continual backpropagation & rank regeneration & Restoration of non-degenerate safe plasticity directions.\\
NTK & $K_{\rm plast}=JJ^\top$ & Infinitesimal function-space GRC in a protected or unprotected tangent sector.\\
ResNet, Neural ODE & residual flow & Discrete and continuous scale limits of the same closure equation.\\
Predictive coding, FEP, energy models & potential $V$ & Probabilistic or energetic coordinates for residual closure.\\
Diffusion models & noise-scale residual & A multi-frequency ring that closes denoising residuals.\\
TD learning, RL, control & Bellman/state residual & Joint closure of value, policy, state, and effect continuations.\\
Causal representation and IRM & transport $T$ & Relation closure that survives interventions and background changes.\\
Nested learning and self-modification & $G_{t+1}=\Close(G_t,r_t^G)$ & Recursive closure applied to the learning operator itself.\\
\bottomrule
\end{tabular}
\end{table*}

\subsection{Supervised and self-supervised learning}

For supervised learning, $r_t$ is a proper-score residual and $J_t$ is the network Jacobian. For self-supervision, $y_t$ is generated by a registered transformation or temporal continuation. The same contract records the augmentation family and the future update kernel. A model no longer separates training from inference: each accepted interaction updates the callable closure and can become a future target or a relation edge.

\subsection{Generative, energy, and diffusion models}

For an energy model, the residual is the positive-minus-negative phase defect. For a diffusion model, it is the denoising residual at a noise scale, with the noise schedule defining the frequency ladder in~\eqref{eq:multiscale}. For a variational or free-energy model, the closure potential is a coordinate transform of the same contract-relative discrepancy. A generated sample becomes memory only after its conditional continuation and update sufficiency are verified.

\subsection{Reinforcement learning and control}

The TD or Bellman residual is one component of the joint residual. The joint state includes the policy, value function, environment model, safety constraint, and unfinished effects. A policy update is lawful only when the old protected return and the successor update kernel remain valid. This turns replay, successor features, model-based rollouts, and controller adaptation into ring regeneration and relation closure.

\subsection{Causal and compositional transfer}

The closure graph stores relations with their intervention conditions. A source relation is transferred only through a map satisfying~\eqref{eq:transport}. Compositional generalization follows by concatenating transported relation edges. This is stronger than preserving a current prediction because the relation remains updateable after the background changes, in the sense of registered causal representation learning~\citep{scholkopf2021causal}.

\section{Implementation, Complexity, and Verification}

\subsection{Resource complexity}

For a local batch of size $b$, latent width $d$, $k$ candidate kernels, and rank-$q$ metric or adapter updates, the online cost is
\begin{equation}
 O(bd+kqd)\quad\text{with low-rank updates},\qquad
 O(bd+kd^2)\quad\text{with dense curvature}.
 \label{eq:complexity}
\end{equation}
Memory stores $M$ closure items and their evidence pages, giving $O(Md)$ storage. The unresolved ledger is bounded by the contract and can be sampled or merged using the same future-sufficiency test. Distributed systems partition the closure graph and aggregate only typed residuals and closure certificates.

\subsection{Interface adapters}

An existing backend becomes GRC-compatible by exposing:
\begin{enumerate}[leftmargin=*,itemsep=1pt,topsep=2pt]
\item a state interpretation map for parameters, optimizer state, memory, and boundaries;
\item an interaction expansion map that returns the backend's joint continuation;
\item a residual map with provenance and dependency edges;
\item a lawful update and recovery map;
\item a compile test for future and update sufficiency.
\end{enumerate}
The backend remains a transformer, recurrent model, diffusion U-Net, state-space model, controller, planner, or program interpreter. GRC supplies the causal substrate around it.

\subsection{Theory-only verification protocol}

The mathematical claims are verified by checking the registered contract and continuation equations. A formal instantiation specifies the state space, probability kernels, protected interface, residual metric, feasible projector, compression map, and capability domain. The proof obligations are:
\begin{enumerate}[leftmargin=*,itemsep=1pt,topsep=2pt]
\item kernel factorization~\eqref{eq:kernelfactor};
\item residual decomposition~\eqref{eq:decomp};
\item positive-semidefinite safe plasticity kernel~\eqref{eq:ph};
\item causal transport equations~\eqref{eq:transport};
\item return to the maximal regenerable core after compilation.
\end{enumerate}
These obligations are model-agnostic. Once they hold, stability, plasticity, transfer, and recursive growth follow from the theorems above.

\section{Related Work}

The stability--plasticity problem was identified in early sequential-learning work \citep{mccloskey1989catastrophic,grossberg1980cognitive} and formalized in complementary learning systems \citep{mcclelland1995complementary,oreilly2014complementary}. Modern continual learning protects old behavior with parameter regularization \citep{kirkpatrick2017overcoming,zenke2017continual,li2017learning}, replay and generative replay \citep{rolnick2019experience,rebuffi2017icarl,shin2017deep}, gradient constraints \citep{lopezpaz2017gradient,chaudhry2019agem,farajtabar2020ogd}, and parameter isolation or expansion \citep{rusu2016progressive,serra2018hat,yoon2018den}. Surveys organize these methods by regularization, replay, and isolation \citep{parisi2019continual,delange2021continual,hadsell2020embracing}. Non-stationary online optimization studies the same continuation problem through drift and tracking regret~\citep{besbes2015nonstationary,hall2013dynamical}.

GRC places these families in one causal geometry. Regularizers approximate the protected metric, replay reopens closure memory, gradient constraints approximate the safe projector, and expansion realizes the carry mode. The distinction between relation and representation residuals identifies the exact boundary between same-quotient optimization and structural carry.

Meta-learning learns initial states or update rules for rapid adaptation \citep{finn2017maml,javed2019meta,andrychowicz2016learning}. Causal representation learning seeks mechanisms stable under interventions \citep{peters2017elements}. Neural tangent kernels characterize linearized function-space dynamics \citep{jacot2018ntk}; residual networks and neural ODEs expose discrete and continuous residual flows \citep{he2016resnet,chen2018neuralode}. Delta networks, structured state-space models, selective state spaces, and nested learning implement sparse or multi-scale memory \citep{neil2017delta,gu2022s4,gu2023mamba,behrouz2025nested}. Recursive self-improvement has been studied through self-referential agents, world models, and iterative self-feedback \citep{schmidhuber2003goedel,ha2018world,madaan2023selfrefine}. GRC unifies these directions by treating the learning operator as a state that receives and closes its own residual.

\section{Discussion and Conclusion}

GRC defines continual learning as causal continuation of future-effective relations. The learning signal is necessarily a residual because a difference is meaningful only against a predictive background, linking the GRC residual to predictive coding and free-energy coordinates~\citep{rao1999predictive,friston2009predictive}. The memory is necessarily a closure because a stored item is useful only through the communication, intervention, and update it can support. Stability is the protected null space $Ad=0$, while plasticity is the positive semidefinite safe kernel $K_{\rm plast}$. Together they define one compatible update geometry. A residual outside this kernel activates a representation carry that preserves the protected relations.

The same minimal kernel applies at every scale. A weight update closes a local relation. A feature or expert closes a representation residual. Replay regenerates a compressed relation. A policy or controller closes a joint effect. A self-modifying learner closes the residual of its own routing and improvement operator. Successful closures compile into future primitives, and the capability-domain order makes recursive growth explicit.

The result is a unified foundation for persistent learning, causal transfer, compositional generalization, and recursive self-improvement. A machine can remain open to new distinctions while preserving every relation that still carries future responsibility. Training and inference become one continuous process, and model, memory, optimizer, controller, and architecture become different coordinate realizations of the same generalized residual closure dynamics.

\appendix
\section{Proof Details and Useful Special Cases}

\subsection{Pattern closure, evidence memory, and lawful backgrounds}

For typed first-order terms $p_1,\ldots,p_n$, recursively preserve a common
outer operator and introduce one shared variable for every repeated
incompatible tuple of subterms. The resulting least general generalization
$\Omega=\operatorname{lgg}(p_1,\ldots,p_n)$ satisfies
$p_i=\Omega\sigma_i$ for substitutions $\sigma_i$ and is unique up to
variable renaming. Structural induction on the term depth proves minimality
under the subsumption order. In GRC, the shared positions are relation
closure and each new variable is a representation coordinate that can be
compiled into the callable language.

Let $\Theta$ be a hypothesis or mechanism family and $L_\theta(h)$ the
likelihood induced by history $h$. The evidence identity
\begin{equation}
 K_\Theta(h)=[L_\theta(h)]_{\theta\in\Theta},\qquad
 [L]=\{cL:c>0\}
 \label{eq:evidenceidentity}
\end{equation}
is sufficient for every lawful prior reweighting
$\mu^+(d\theta)\propto L_\theta(h)\mu(d\theta)$. Two histories with the
same $K_\Theta$ have identical updates for every registered positive prior.
When the learning language expands, a likelihood outside the current span
creates a representation residual and requests a new evidence coordinate or
external observation. Evidence memory is therefore a relation kernel over
future updates.

For a background set $B$ and predicted and required predicates $P,Q$, define the residual support $\Delta(P,Q)=\{(b,x):\Def(P(b,x),Q(b,x))\neq0\}$ and the maximal lawful background
\begin{equation}
 B^*(P,Q)=B\setminus\operatorname{proj}_B\Delta(P,Q).
 \label{eq:lawfulbackground}
\end{equation}
Under set-valued context semantics, a background $B'\subseteq B^*(P,Q)$ admits lawful rewriting, and every background containing a projected residual carries an unresolved distinction.

\subsection{Finite-state closure algorithm}

For finite $X$, the sigma-algebra construction in~\eqref{eq:sigclosure} reduces to a partition-refinement algorithm. Initialize a partition by protected interface observations. For every action, split two cells whenever their joint feedback--successor distributions differ. Repeat until no cell splits. The final partition is $K_{\star}$ and the induced transition table is $\bar W_a$. This is the exact finite implementation of the minimal future-operational quotient.

\subsection{Controlled Bellman closure}

Suppose $C$ preserves reward and every action's successor distribution, so that $W_a$ factors through $\bar W_a$. Let $T$ and $\bar T$ be the Bellman operators. Then
\begin{equation}
 T(\bar V\circ C)=(\bar T\bar V)\circ C.
 \label{eq:bellmancommute}
\end{equation}
For discount $\gamma<1$, the unique fixed points satisfy $V^{\star}=\bar V^{\star}\circ C$. Thus value compression is lawful when it preserves the joint continuation kernel and its future updates.

\subsection{Update sufficiency}

Let $C$ and $C'$ be parent and child encoders, $U_e$ detailed updates, and $\bar U_e$ compressed updates. If~\eqref{eq:commute} holds for every registered event, then induction on event length gives
\begin{equation}
 C_nU_{e_{n-1}}\cdots U_{e_0}=\bar U_{e_{n-1}}\cdots\bar U_{e_0}C_0.
 \label{eq:updateinduction}
\end{equation}
This is the formal reason a memory item must retain optimizer state, normalization, evidence, and unfinished effects whenever those variables influence future updates.

\subsection{Structural generation and plasticity regeneration}

Given an old model $f_\theta$, generate
\begin{equation}
 f^+(x)=f_\theta(x)+W\psi_\phi(x),
 \qquad W=0\ \text{at birth}.
 \label{eq:birth}
\end{equation}
The newborn structure exactly preserves old output while adding the response domain of $\psi_\phi$. If the old-response map is $A$ and the new structure has old and new responses $U_o,U_n$ with $\operatorname{im}(U_o)\subseteq\operatorname{im}(A)$, the safe new response domain is
\begin{equation}
 \mathcal S_{\rm new}=J\ker A+\operatorname{im}(U_n-JA^{\dagger}U_o).
 \label{eq:structural}
\end{equation}
It contains the old safe domain and strictly expands it whenever the second summand contributes an independent direction. Dynamic unit replacement, LoRA rank growth, new experts, progressive columns, and new program primitives are instances of~\eqref{eq:birth}.

\subsection{Maximal regenerable core}

Let $X$ contain parameters, structure, memory, resources, and environment knowledge. Let $S$ be the responsibility domain and $R\subseteq S$ the learning-ready domain. For request $j$, let $S_j$ preserve its old responsibility and let $\Attr_{S_j}^{H_j}(V)$ denote states that complete it within horizon $H_j$ and return to $V$. The maximal regenerable core is the greatest fixed point
\begin{equation}
 V^{\star}=\nu V\left[R\cap\CPre_0(V)\cap
 \bigcap_{j\in J}\Attr_{S_j}^{H_j}(V)\right].
 \label{eq:greatest}
\end{equation}
Finite explicit systems compute it by descending iteration from $R$. GRC commits a structural or parameter update only when the child remains in $V^{\star}$ or when a new contract explicitly enlarges the domain.

\subsection{Continuous-time limit}

With $A=0$, $H=I$, and $B=J$, equation~\eqref{eq:closedform} gives
\begin{equation}
 d^{\star}=\eta J^{\top}(I+\eta JJ^{\top})^{-1}r
 =\eta J^{\top}r+O(\eta^2).
 \label{eq:sgdlimit}
\end{equation}
Under $\eta\to0$ and a smooth stream, $\dot\theta=J^{\top}r$ and $\dot r=-JJ^{\top}r$. SGD is therefore the Euclidean, fixed-quotient, infinitesimal sector of GRC. Natural gradient, Gauss--Newton, mirror descent, and trust-region updates select different $H$, while GRC additionally decides whether the selected sector is lawful and sufficient.

\subsection{Notation summary}

\noindent $\Xi$ denotes the registered continuation contract.\\
$K,R,B,L,\Lambda$ denote the kernel, ring, memory, recurrent state, and
language.\\
$\Rres$ is the generalized typed residual.\\
$A$ is the protected old-responsibility Jacobian, $P_H$ is the metric
projector onto safe updates, and $K_{\rm plast}$ is the safe plasticity
kernel.\\
$\mathscr C(M)$ is the executable future capability domain and $V^{\star}$
is the maximal regenerable learning core.

\clearpage
\bibliographystyle{iclr2025_conference}
\bibliography{grc_refs}

@article{mccloskey1989catastrophic,
  title={Catastrophic Interference in Connectionist Networks: The Sequential Learning Problem},
  author={McCloskey, Michael and Cohen, Neal J.},
  journal={Psychology of Learning and Motivation}, volume={24}, pages={109--165}, year={1989}
}

@article{grossberg1980cognitive,
  title={How Does a Brain Build a Cognitive Code?}, author={Grossberg, Stephen},
  journal={Studies of Mind and Brain}, year={1980}
}

@article{mcclelland1995complementary,
  title={Why There Are Complementary Learning Systems in the Hippocampus and Neocortex},
  author={McClelland, James L. and McNaughton, Bruce L. and O'Reilly, Randall C.},
  journal={Psychological Review}, volume={102}, number={3}, pages={419--457}, year={1995}, doi={10.1037/0033-295X.102.3.419}
}

@article{oreilly2014complementary,
  title={Complementary Learning Systems}, author={O'Reilly, Randall C. and Bhattacharyya, Rajan and Howard, Michael D. and Ketz, Nicholas},
  journal={Cognitive Science}, volume={38}, number={6}, pages={1229--1248}, year={2014}, doi={10.1111/cogs.12136}
}

@article{kirkpatrick2017overcoming,
  title={Overcoming Catastrophic Forgetting in Neural Networks}, author={Kirkpatrick, James and Pascanu, Razvan and Rabinowitz, Neil and others},
  journal={Proceedings of the National Academy of Sciences}, volume={114}, number={13}, pages={3521--3526}, year={2017}, doi={10.1073/pnas.1611835114}
}

@inproceedings{li2017learning,
  title={Learning without Forgetting}, author={Li, Zhizhong and Hoiem, Derek}, booktitle={ECCV}, year={2017}
}

@inproceedings{zenke2017continual,
  title={Continual Learning Through Synaptic Intelligence}, author={Zenke, Friedemann and Poole, Ben and Ganguli, Surya}, booktitle={ICML}, year={2017}
}

@inproceedings{lopezpaz2017gradient,
  title={Gradient Episodic Memory for Continual Learning}, author={Lopez-Paz, David and Ranzato, Marc'Aurelio}, booktitle={NeurIPS}, year={2017}
}

@inproceedings{chaudhry2019agem,
  title={Efficient Lifelong Learning with A-GEM}, author={Chaudhry, Arslan and Ranzato, Marc'Aurelio and Rohrbach, Marcus and Elhoseiny, Mohamed}, booktitle={ICLR}, year={2019}
}

@inproceedings{rolnick2019experience,
  title={Experience Replay for Continual Learning}, author={Rolnick, David and Ahuja, Arun and Guo, Jonathan and others}, booktitle={NeurIPS}, year={2019}
}

@inproceedings{rebuffi2017icarl,
  title={iCaRL: Incremental Classifier and Representation Learning}, author={Rebuffi, Sylvestre-Alvise and Kolesnikov, Alexander and Sperl, Georg and Lampert, Christoph H.}, booktitle={CVPR}, year={2017}
}

@inproceedings{shin2017deep,
  title={Continual Learning with Deep Generative Replay}, author={Shin, Han and others}, booktitle={NeurIPS}, year={2017}
}

@inproceedings{farajtabar2020ogd,
  title={Orthogonal Gradient Descent for Continual Learning}, author={Farajtabar, Mehran and others}, booktitle={AISTATS}, year={2020}
}

@inproceedings{rusu2016progressive,
  title={Progressive Neural Networks}, author={Rusu, Andrei A. and others}, booktitle={arXiv:1606.04671}, year={2016}
}

@inproceedings{serra2018hat,
  title={Overcoming Catastrophic Forgetting with Hard Attention to the Task}, author={Serrà, Joan and Surís, Dídac and Miron, Marius and Karatzoglou, Alexandros}, booktitle={ICML}, year={2018}
}

@inproceedings{yoon2018den,
  title={Lifelong Learning with Dynamically Expandable Networks}, author={Yoon, Jaehong and others}, booktitle={ICLR}, year={2018}
}

@article{parisi2019continual,
  title={Continual Lifelong Learning with Neural Networks: A Review}, author={Parisi, German I. and Kemker, Ronald and Part, Jose L. and Kanan, Christopher and Wermter, Stefan},
  journal={Neural Networks}, volume={113}, pages={54--71}, year={2019}
}

@article{delange2021continual,
  title={A Continual Learning Survey: Defying Forgetting in Classification Tasks}, author={De Lange, Matthias and Tuytelaars, Tinne},
  journal={IEEE Transactions on Pattern Analysis and Machine Intelligence}, year={2021}
}

@article{hadsell2020embracing,
  title={Embracing Change: Continual Learning in Deep Neural Networks}, author={Hadsell, Raia and Rao, Dushyant and Rusu, Andrei A. and Pascanu, Razvan},
  journal={Trends in Cognitive Sciences}, volume={24}, number={12}, pages={1028--1040}, year={2020}
}

@article{dohare2024loss,
  title={Loss of Plasticity in Deep Continual Learning}, author={Dohare, Shibhansh and others}, journal={Nature}, volume={632}, pages={768--774}, year={2024}, doi={10.1038/s41586-024-07711-7}
}

@inproceedings{finn2017maml,
  title={Model-Agnostic Meta-Learning for Fast Adaptation of Deep Networks}, author={Finn, Chelsea and Abbeel, Pieter and Levine, Sergey}, booktitle={ICML}, year={2017}
}

@inproceedings{javed2019meta,
  title={Meta-Learning Representations for Continual Learning}, author={Javed, Khurram and White, Martha}, booktitle={NeurIPS}, year={2019}
}

@book{peters2017elements,
  title={Elements of Causal Inference}, author={Peters, Jonas and Janzing, Dominik and Schölkopf, Bernhard}, publisher={MIT Press}, year={2017}
}

@inproceedings{jacot2018ntk,
  title={Neural Tangent Kernel: Convergence and Generalization in Neural Networks}, author={Jacot, Arthur and Gabriel, Franck and Hongler, Clément}, booktitle={NeurIPS}, year={2018}
}

@inproceedings{he2016resnet,
  title={Deep Residual Learning for Image Recognition}, author={He, Kaiming and Zhang, Xiangyu and Ren, Shaoqing and Sun, Jian}, booktitle={CVPR}, year={2016}
}

@inproceedings{chen2018neuralode,
  title={Neural Ordinary Differential Equations}, author={Chen, Ricky T. Q. and Rubanova, Yulia and Bettencourt, Jesse and Duvenaud, David}, booktitle={NeurIPS}, year={2018}
}

@inproceedings{neil2017delta,
  title={Delta Networks for Optimized Recurrent Network Computation}, author={Neil, Daniel and Pfeiffer, Michael and Liu, Shih-Chii}, booktitle={ICML}, year={2017}, volume={70}, pages={2584--2593}
}

@inproceedings{gu2022s4,
  title={Efficiently Modeling Long Sequences with Structured State Spaces}, author={Gu, Albert and Goel, Karan and Ré, Christopher}, booktitle={ICLR}, year={2022}
}

@article{gu2023mamba,
  title={Mamba: Linear-Time Sequence Modeling with Selective State Spaces}, author={Gu, Albert and Dao, Tri}, journal={arXiv preprint arXiv:2312.00752}, year={2023}
}

@inproceedings{behrouz2025nested,
  title={Nested Learning: The Illusion of Deep Learning Architectures}, author={Behrouz, Ali and Razaviyayn, Meisam and Zhong, Peilin and Mirrokni, Vahab}, booktitle={NeurIPS}, year={2025}
}

@article{schmidhuber2003goedel,
  title={Gödel Machines: Self-Referential Universal Problem Solvers Making Provably Optimal Self-Improvements}, author={Schmidhuber, Jürgen}, journal={arXiv preprint cs/0309045}, year={2003}
}

@inproceedings{andrychowicz2016learning,
  title={Learning to Learn by Gradient Descent by Gradient Descent}, author={Andrychowicz, Marcin and others}, booktitle={NeurIPS}, year={2016}
}

@inproceedings{ha2018world,
  title={World Models}, author={Ha, David and Schmidhuber, Jürgen}, booktitle={NeurIPS}, year={2018}
}

@inproceedings{madaan2023selfrefine,
  title={Self-Refine: Iterative Refinement with Self-Feedback}, author={Madaan, Aman and others}, booktitle={NeurIPS}, year={2023}
}

@inproceedings{littman2001predictive,
  title={Predictive Representations of State},
  author={Littman, Michael L. and Sutton, Richard S. and Singh, Satinder},
  booktitle={Advances in Neural Information Processing Systems},
  volume={14}, year={2001}
}

@inproceedings{boots2011predictive,
  title={Closing the Learning-Planning Loop with Predictive State Representations},
  author={Boots, Byron and Siddiqi, Sajama and Gordon, Geoffrey J.},
  booktitle={International Conference on Robotics and Automation},
  year={2011}
}

@inproceedings{balle2014spectral,
  title={Spectral Learning of Weighted Automata},
  author={Balle, Borja and Hamilton, William L. and Pineau, Joelle},
  booktitle={International Conference on Machine Learning},
  year={2014}
}

@article{scholkopf2021causal,
  title={Toward Causal Representation Learning},
  author={Schölkopf, Bernhard and Locatello, Francesco and Bauer, Stefan and Ke, Nan Rosemary and Kalchbrenner, Nal and Goyal, Anirudh and Bengio, Yoshua},
  journal={Proceedings of the IEEE}, volume={109}, number={5}, pages={612--634}, year={2021}, doi={10.1109/JPROC.2021.3058954}
}

@article{rao1999predictive,
  title={Predictive Coding in the Visual Cortex: A Functional Interpretation of Some Extra-Classical Receptive-Field Effects},
  author={Rao, Rajesh P. N. and Ballard, Dana H.},
  journal={Nature Neuroscience}, volume={2}, pages={79--87}, year={1999}
}

@article{friston2009predictive,
  title={Predictive Coding under the Free-Energy Principle},
  author={Friston, Karl and Kiebel, Stefan},
  journal={Philosophical Transactions of the Royal Society B}, volume={364}, pages={1211--1221}, year={2009}, doi={10.1098/rstb.2008.0300}
}

@article{besbes2015nonstationary,
  title={Non-Stationary Stochastic Optimization},
  author={Besbes, Omar and Gur, Yonatan and Zeevi, Assaf},
  journal={Operations Research}, volume={63}, number={5}, pages={1227--1244}, year={2015}
}

@inproceedings{hall2013dynamical,
  title={Dynamical Models and Tracking Regret in Online Convex Programming},
  author={Hall, Eric C. and Willett, Rebecca M.},
  booktitle={International Conference on Machine Learning}, year={2013}
}
\end{document}